\documentclass[journal]{IEEEtran}
\usepackage[T1]{fontenc}
\usepackage{amsmath,amssymb}
\usepackage{graphicx}
\usepackage{booktabs,tabularx}
\usepackage{microtype}
\usepackage{xcolor}
\usepackage{cite}
\usepackage{xurl}
\usepackage[hidelinks]{hyperref}
\usepackage{orcidlink}

\begin{document}
\title{Same Planned Downtime, Different Risk: Communication Outage Timing in Robot Swarms}
\author{Chongwen~Dong\,\orcidlink{0009-0001-9334-9716}, Tianyi~Ma, and~Mithun~Paul~Saint-Germain\orcidlink{0000-0002-3898-9008}

\thanks{Chongwen Dong and Tianyi Ma are with the Department of Mechanical Engineering, Northern Arizona University, Flagstaff, AZ 86011, USA.}%
\thanks{Mithun Paul Saint-Germain is with the School of Informatics, Computing, and Cyber Systems, Northern Arizona University, Flagstaff, AZ 86011, USA.}%
\thanks{Corresponding author: Chongwen Dong (e-mail: \href{mailto:chongwendong5@gmail.com}{chongwendong5@gmail.com}).}%
}
\maketitle

\begin{abstract}
Robots in a swarm use messages from their neighbors to move together. When those messages stop arriving, the swarm can lose coordination even though each robot can still move. We tested how the order of communication outages affects recovery in a simulated swarm of 60 robots. We shuffled outage schedules before and after a disturbance while preserving each robot’s planned downtime and how often the same groups lost reception together. In independent trials with frequent outages, failure risk was 12.5 percentage points higher under the original schedules than under the shuffled schedules when robots continued to align using stored neighbor velocities. Suspending that alignment increased failures from 72 to 127 out of 128 trials and left an observed difference of only 1.6 percentage points between schedules. In follow-up tests, collisions occurred earlier under the original schedules even when both schedules ended with the same failure rate. We thus arrive at the conclusion that outage schedules therefore should consider measuring both how often the swarm fails and when collisions occur.
\end{abstract}


\section{Introduction}
\label{sec:introduction}

In a decentralized swarm, robots work together without a central controller. Each robot uses information from nearby robots to decide how to move, so its response can affect the whole group~\cite{brambilla2013,olfati2006}. A robot may temporarily stop receiving messages from its neighbors while it continues moving. Such interruptions can disrupt the group even when other robots are still working~\cite{bjerknes2013}. Their effects depend on when the interruptions occur and how robots use information received earlier.

Research on interrupted communication has examined whether robot groups remain stable and reach a coordinated state~\cite{hespe2024,manfredi2020}. Other work improves tracking tasks with drones by delivering more up-to-date information~\cite{tripathi2023}, or helps robots avoid collisions by predicting their neighbors' motion~\cite{ballotta2025}. Experiments in collaborative mapping also find different performance when message losses occur independently or in bursts, even at the same average loss rate~\cite{wake2026}. These findings motivate a comparison that separates interruption order and stored-information use from the amount of planned downtime. Planned downtime is the total time a robot is scheduled to lose reception over the full trial. Matching planned exposure also requires preserving how often each group of robots loses reception together within each task phase.

The remaining question is how interruption timing and the use of stored information affect a decentralized swarm's overall risk of task failure under these matched conditions. A small difference between schedules is not enough to judge reliability: both may support successful task completion, or both may lead to failure.

To answer this question, we use paired simulations in which a swarm must recover coordinated motion within a fixed time. We compare original interruption schedules with versions shuffled within each task phase. For each schedule, one condition retains the feedback based on stored neighbor velocities during interruptions, while the other suspends it. The compared runs use the same starting conditions and the same random motion noise. We also vary how often interruptions occur and compare controllers from the same family to examine how far the findings apply. Thus our contributions in this work are as follows:
\begin{enumerate}
\item  A paired simulation protocol that changes the order of communication outages while preserving each robot’s planned downtime and how often the same groups lose reception together.
\item Independent experiments with a simulated 60-robot swarm showing that the order of frequent outages affects recovery when robots continue to align using stored neighbor velocities.
\item A demonstration that suspending this alignment can lead to near-universal failure under both outage schedules, and that even identical final failure rates can hide large differences in when collisions occur.
\end{enumerate}

\begin{figure*}[!t]
\centering
\includegraphics[width=\textwidth]{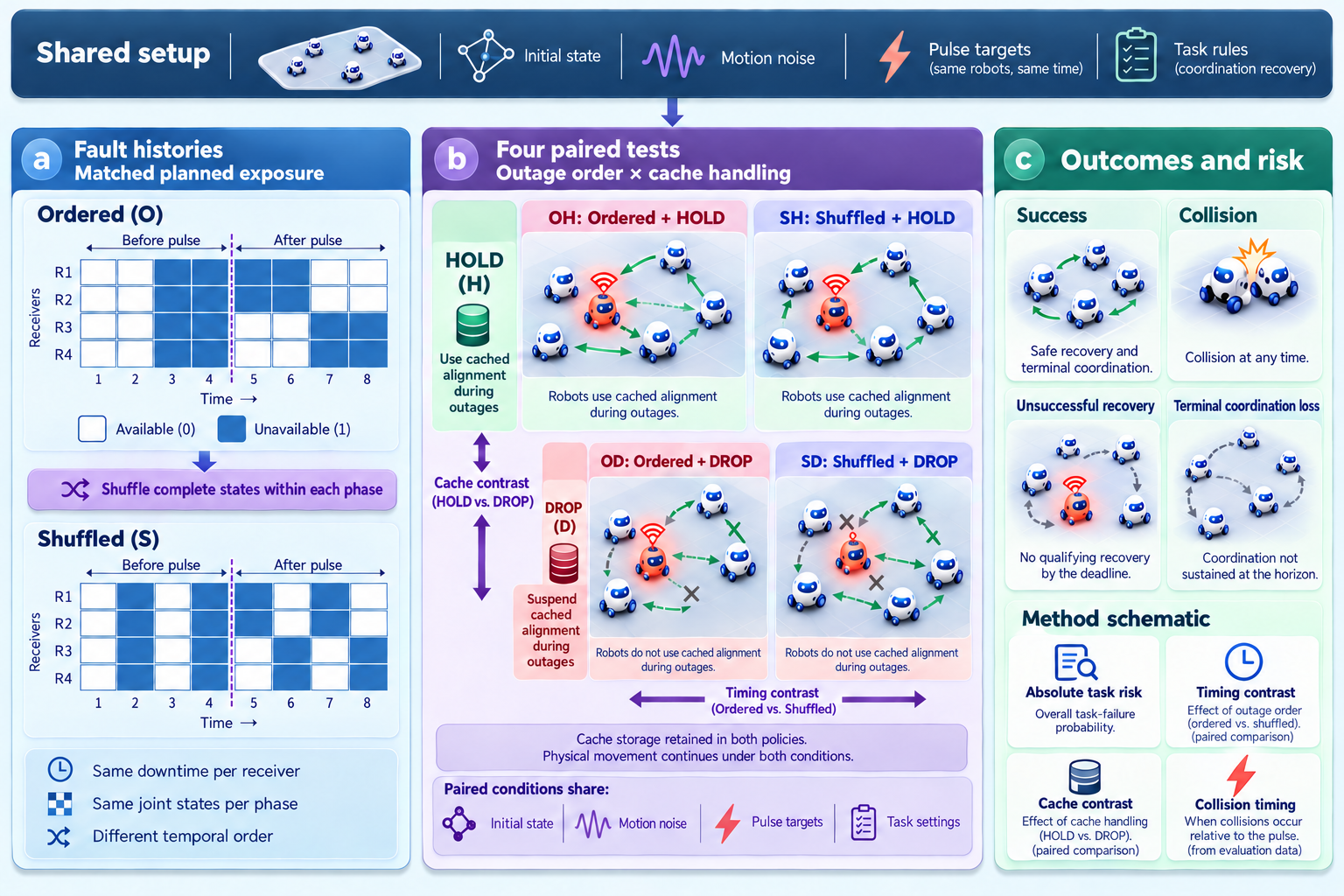}
\caption{Overview of the exposure-matched comparison. (a) Time steps are shuffled separately before and after the disturbance, moving all robots' reception states together. Each receiver's planned downtime and how often each group loses reception together stay unchanged; blue cells mark outages. (b) The four tests combine interruption order with HOLD (use stored neighbor velocities for alignment) or DROP (suspend that alignment without erasing stored values). Compare columns for interruption order and rows for cache handling. (c) Task outcomes are used to compare overall failure risk, differences between paired conditions, and when collisions occur.}
\label{fig:method-workflow}
\end{figure*} 

\section{Related Work}
\label{sec:related-work}

\subsection{Swarm reliability and task specifications}

Fault-tolerance analysis combines a $k$-out-of-$N$ model, in which at least $k$ of $N$ robots must remain operational, with swarm self-repair~\cite{bjerknes2013}, while probabilistic finite-state models connect robot behavior and wireless connectivity to macroscopic swarm states~\cite{winfield2008}. These models relate component-level conditions to collective behavior, but evaluating safe recovery within a deadline also requires an explicit criterion for task failure.

To preserve performance as components degrade, O'Keeffe~\cite{okeeffe2025} compares predictive and reactive maintenance in swarm foraging. Holdcroft et al.~\cite{holdcroft2026} instead preserve locomotion in physically connected modular robots by sharing power, sensing, and communication resources locally.

Formal guarantees address precedence violations in centralized coordination~\cite{mannucci2019} and convergence in message-loss-tolerant rendezvous~\cite{manfredi2020}. Taylor et al.~\cite{taylor2024} report comparable decentralized coverage performance with limited and full connectivity under a safety-aware controller, showing that connectivity requirements depend on the task and control law.

\subsection{Temporal structure of communication failures}

Hespe et al.~\cite{hespe2024} derive sufficient conditions for distributionally robust mean-square stability under spatio-temporally correlated packet loss. Zhao et al.~\cite{zhao2026} examine timing through synchronized and staggered broadcasts in multi-robot exploration, keeping per-robot transmission rates fixed and including approximately byte-matched map-update controls.

Wake et al.~\cite{wake2026} compare independent and Gilbert--Elliott burst losses at the same average loss level in collaborative mapping. However, matching average loss does not fix each receiver's planned downtime or how often particular groups of receivers are unavailable together within each task phase, so it does not isolate temporal order alone.

For intermittent data faults, the preprint by O\u{g}uz et al.~\cite{oguz2025} combines self-organized backup paths with distributed detection and temporary rerouting during formation control. Its focus is on limiting the propagation of faulty relative-position data through a persistent network.

\subsection{Information handling during interruptions}

At the controller--actuator interface, Schenato~\cite{schenato2009} finds no uniform ranking between zero-input (applying zero control input after a command is lost) and hold-input (retaining the previous control input) strategies under a linear quadratic objective with separately optimized static gains. These strategies compensate for lost actuator commands, rather than determine how to use stored neighbor information.

At the policy-update layer, Dong et al.~\cite{dong2026schema} use a schema-bounded language-model interface and retain the active robot policy when a refinement response cannot be parsed into a dictionary.

Other approaches estimate missing information: Liuzza et al.~\cite{liuzza2016} propagate neighbor dynamics between communication events, while Schack et al.~\cite{schack2024} use communication absence to refine teammate-state estimates. Ballotta and Talak~\cite{ballotta2025} combine received data and information age (the time elapsed since generation of the latest received update) with learned state prediction to improve distributed collision avoidance under delays.

WiSwarm manages transmission queues and discards superseded updates before transmission to improve information freshness and drone tracking~\cite{tripathi2023}. Lee et al.~\cite{lee2026} connect information age to reachable-state uncertainty and use a safety-related timeliness constraint to design multi-hop communication topologies.

At the behavioral level, Rausch et al.~\cite{rausch2020} find that probabilistically ignoring incoming messages can improve adaptation in proximity-network foraging. These benefits in information delivery, estimation, and foraging leave open how retaining or suspending stored motion feedback affects absolute task-failure risk when planned receiver downtime and simultaneous outages are matched.

\section{Methodology}
\label{sec:methodology}

To distinguish fault timing from planned receiver unavailability, we use an exposure-matched paired simulation protocol (Fig.~\ref{fig:method-workflow}). The protocol proceeds through task definition, receiver-history construction, cache handling, staged evaluation, and risk analysis.

\subsection{Swarm model and recovery task}
\label{sec:swarm-task}

\begin{figure*}[!t]
\centering
\includegraphics[width=\textwidth]{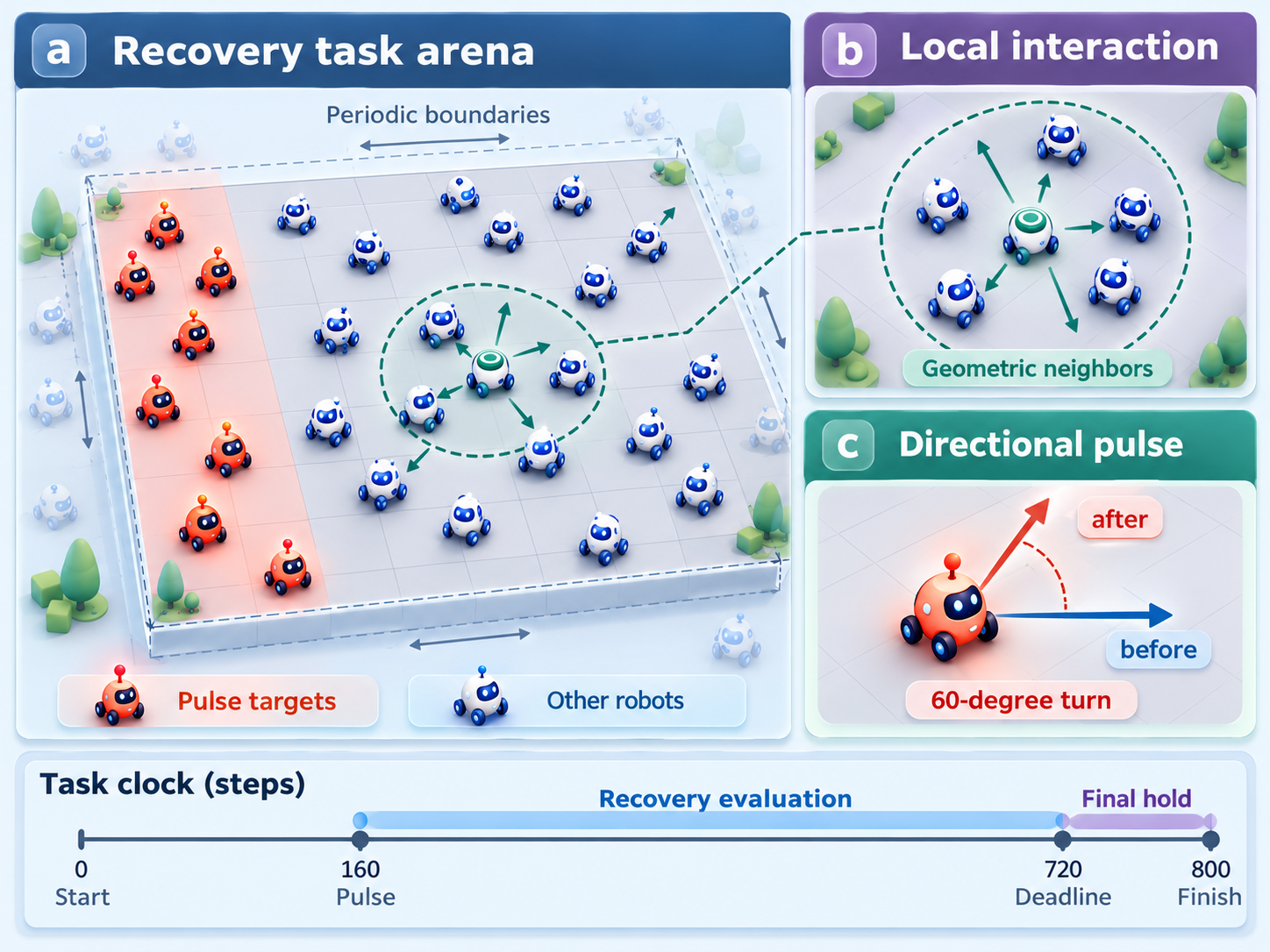}
\caption{Recovery task and local interactions. (a) Robots move in a periodic arena: crossing one edge brings them back through the opposite edge. Highlighted robots receive the directional disturbance, or pulse. (b) Local neighbors and motion directions. (c) The pulse turns selected robots' velocities by 60 degrees. The timeline marks the pulse, recovery deadline, and final period during which coordination must be maintained.}
\label{fig:task-scene}
\end{figure*}

Our task requires collision-free motion throughout the trial, recovery after a directional disturbance, and sustained coordination at the horizon (Fig.~\ref{fig:task-scene}). We simulated $N=60$ omnidirectional robots in a square periodic domain using NetLogo~\cite{wilensky1999netlogo}. Robot $i$ has position $\mathbf x_i$ and velocity $\mathbf v_i$. The interaction radius is $R=1$, and the domain side is $L=\sqrt{N\pi R^2/\eta}$, with $\eta\in\{5,8\}$. Thus, $\eta$ sets a nominal neighborhood size through the domain area, while the actual neighborhood changes with motion. Let $\boldsymbol\delta_L$ denote the componentwise minimum-image displacement on the periodic domain. The relative displacement, distance, and neighborhood are
\begin{equation}
\begin{aligned}
\mathbf d_{ij}&=\boldsymbol\delta_L(\mathbf x_j-\mathbf x_i),\\
r_{ij}&=\|\mathbf d_{ij}\|,\\
\mathcal N_i&=\{j\ne i:r_{ij}<R\}.
\end{aligned}
\label{eq:neighbors}
\end{equation}
The direction $\mathbf e_{ij}$ is $\mathbf d_{ij}/r_{ij}$ for $r_{ij}>10^{-10}$ and zero otherwise. Initial positions were sampled uniformly by sequential rejection, requiring center distances greater than $2.1r_b$, where the body radius is $r_b=0.04$. Initial headings were independent $\mathcal N(0,0.08^2)$ draws, with speed $v_0=1$.

Relative-velocity feedback supplies alignment, following the velocity-matching component of classical flocking control~\cite{olfati2006}. The acceleration command combines self-propulsion, radial interaction, alignment, and short-range repulsion:

\begin{equation}
\begin{aligned}
\mathbf u_i={}&k_s(v_0^2-\|\mathbf v_i\|^2)\mathbf v_i\\
&+k_p\sum_{j\in\mathcal N_i}\frac{r_{ij}-d_*}{R}\mathbf e_{ij}
\\
&+\mathbf u_i^{\mathrm{align}}+\mathbf u_i^{\mathrm{rep}},
\end{aligned}
\label{eq:controller}
\end{equation}
Here, $k_s=1$, $k_p=0.6$, and $d_*=0.38$. The self-propulsion term maintains motion near $v_0$, while the radial term attracts distant neighbors and repels close ones. Short-range repulsion is
\begin{equation}
\mathbf u_i^{\mathrm{rep}}=-g\!\sum_{\substack{j\in\mathcal N_i\\0<r_{ij}<r_s}}
\left(\frac{r_s-r_{ij}}{r_s-2r_b}\right)^2\mathbf e_{ij},
\label{eq:repulsion}
\end{equation}
with $g=3$ and $r_s=0.38$. Neighbor contributions are summed without degree normalization. Section~\ref{sec:cache} defines the alignment term.

Before each motion update, all robots use a common snapshot of the swarm. With $\operatorname{clip}_c$ denoting norm clipping at $c$, one step is
\begin{equation}
\begin{aligned}
\mathbf a_i(k)&=\operatorname{clip}_{3}(\mathbf u_i(k)),\\
\mathbf v_i(k+1)&=\operatorname{clip}_{2}\!\Bigl(\mathbf v_i(k)
+\Delta t\,\mathbf a_i(k)\\
&\qquad+\sigma\sqrt{\Delta t}\,\boldsymbol\xi_i(k)\Bigr),\\
\mathbf x_i(k+1)&=(\mathbf x_i(k)+\Delta t\,\mathbf v_i(k+1))\bmod L,
\end{aligned}
\label{eq:integration}
\end{equation}
where $\Delta t=0.025$, $\sigma=0.02$, and $\boldsymbol\xi_i(k)\sim\mathcal N(\mathbf0,I_2)$. Additional actuator lag and fixed message delay are zero. Each planned trajectory contains 800 steps, or 20 simulation time units. A committed state is the stored swarm state after a motion update: control step $k$ produces committed state $k+1$. Any disturbance is applied at the start of the control step, before that update.

At the beginning of control step 160, the velocities of the 15 robots with the smallest initial horizontal coordinates are rotated by $60^\circ$. Each block is a set of matched simulation runs (rollouts) sharing initial positions and velocities, robot identities, disturbance targets, physical parameters, and complete motion-noise inputs. Recovery is evaluated at each committed state using directional coordination, mean speed, and geometric cohesion:
\begin{equation}
\begin{aligned}
P(k)&=\frac{\|\sum_i\mathbf v_i(k)\|}{\sum_i\|\mathbf v_i(k)\|+10^{-12}},\\
\bar V(k)&=N^{-1}\sum_i\|\mathbf v_i(k)\|,\\
C(k)&=N_{\mathrm{LCC}}(k)/N,
\end{aligned}
\label{eq:quality}
\end{equation}
Here, $N_{\mathrm{LCC}}$ is the number of robots in the largest connected component of the current geometric radius-$R$ graph, independently of receiver availability. A state qualifies when $P\ge0.8$, $\bar V\ge0.5$, and $C\ge0.9$. Beginning with state 161, a streak counter increments when all three conditions hold and resets otherwise. Recovery is recorded when the streak first reaches 80 at or before step 720. Table~\ref{tab:task-outcomes} defines the exhaustive, mutually exclusive rollout outcomes. The binary label is $Y=0$ only for success and $Y=1$ otherwise.

\begin{table*}[!t]
\centering
\caption{Task-outcome rules in priority order. Collision is absorbing; every noncolliding trajectory runs to step 800.}
\label{tab:task-outcomes}
\small
\begin{tabularx}{\linewidth}{@{}>{\raggedright\arraybackslash}p{0.23\linewidth}>{\raggedright\arraybackslash}Xc@{}}
\toprule
Outcome & Rule & $Y$\\
\midrule
Collision & Swept center distance below $2r_b$ at any motion step, including before the pulse; terminate immediately. & 1\\
Unsuccessful recovery & No collision and no qualifying 80-state streak recorded by step 720. & 1\\
Terminal coordination loss & No collision and recovery recorded, but the qualifying streak at step 800 is shorter than 80. & 1\\
Success & No collision, recovery recorded by step 720, and a terminal qualifying streak of at least 80 at step 800. & 0\\
\bottomrule
\end{tabularx}
\end{table*}

Collision detection minimizes pairwise distance along each piecewise-linear motion segment and checks adjacent periodic images.

\subsection{Exposure-matched receiver-outage histories}
\label{sec:fault-paths}

\begin{figure*}[!t]
\centering
\includegraphics[width=\textwidth]{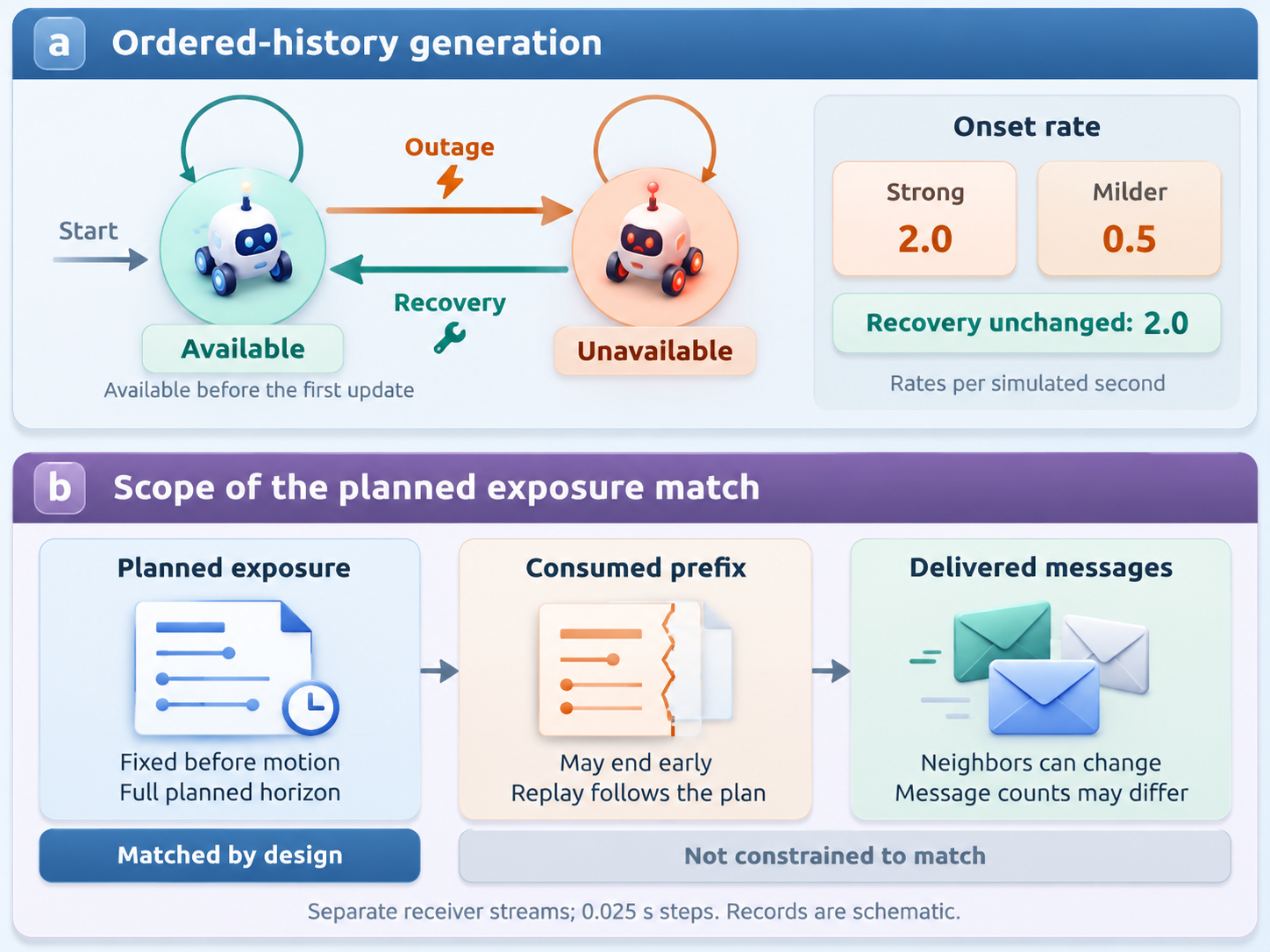}
\caption{Receiver interruptions and exposure matching. (a) Receivers switch between available and unavailable states. Rates are per simulated second; Eq.~\eqref{eq:channel} gives the transition probabilities at each step. The image labels ``Strong'' and ``Milder'' mean frequent and less frequent interruptions, respectively. (b) The full planned schedules are matched. A trial may stop early, so actual downtime can differ, while changing neighbors can change which messages a robot receives.}
\label{fig:receiver-generator}
\end{figure*}

A receiver outage prevents a robot from updating any neighbor-velocity message during that control step; local geometric sensing and actuation remain available. The ordered history (O) is the originally generated receiver-state sequence, before any shuffling. Let $M^O_{ki}=1$ indicate an unavailable receiver and $M^O_{ki}=0$ an available receiver. Each receiver starts available before the first control update and follows a discrete two-state process (Fig.~\ref{fig:receiver-generator}):
\begin{equation}
\begin{aligned}
\Pr(M^O_{ki}=1\mid M^O_{k-1,i}=0)&=1-e^{-\lambda\Delta t},\\
\Pr(M^O_{ki}=0\mid M^O_{k-1,i}=1)&=1-e^{-\mu\Delta t}.
\end{aligned}
\label{eq:channel}
\end{equation}
The receiver process uses $(\lambda,\mu)=(2,2)$ for frequent interruptions and $(0.5,2)$ for less frequent interruptions. The latter setting reduces the outage-entry rate fourfold while keeping receiver recovery unchanged.

For every block, the full $800\times60$ binary matrix of ordered receiver states, or mask, is generated before motion is simulated. Each row represents one control step and each column one receiver. Given this mask, a common row permutation is applied to all receivers within each task phase:
\begin{equation}
M^S_{k,:}=M^O_{\pi_s(k),:},\qquad k\in s.
\label{eq:permutation}
\end{equation}
Each permuted row is a complete receiver-state vector. Independent permutations act within $s=\{1,\ldots,159\}$ and $s=\{160,\ldots,799\}$, separating the pre-disturbance and post-disturbance phases. Row 0 is retained without forcing receiver availability. For each receiver and phase,
\begin{equation}
\sum_{k\in s}M^O_{ki}=\sum_{k\in s}M^S_{ki}.
\label{eq:exposure}
\end{equation}
The construction also preserves the exact multiset of complete receiver-state vectors within that phase. Thus, temporal ordering and outage runs change without changing receiver-wise planned downtime or phase-wise joint-state counts. The shuffled path is a permutation contrast, not a new independent-loss realization.

Consumed exposure is the receiver downtime actually encountered before a trial ends. It can differ between matched histories when a collision ends a trial early; delivered information can also differ as neighborhoods change. Trajectories are not rematched or selected using these consequences of the intervention.

\subsection{Cache handling and paired rollout execution}
\label{sec:cache}

Given a receiver history, HOLD and DROP determine whether stored neighbor information contributes to alignment during an outage. An available receiver updates its cache with the current snapshot velocity of each geometric neighbor. During an outage, stored values remain unchanged. Let $\hat{\mathbf v}_{ij}$ be receiver $i$'s last received velocity from $j$, and let $\mathcal K_i\subseteq\mathcal N_i$ contain current neighbors with a previously received message. Never-seen messages are omitted. HOLD uses the cached values during an outage, whereas DROP suspends their alignment contribution without erasing the cache. Both policies use newly updated messages when the receiver is available.

For policy $p\in\{H,D\}$, the alignment term is
\begin{equation}
\mathbf u_i^{\mathrm{align}}=
k_a\chi_i^p(k)\sum_{j\in\mathcal K_i(k)}
w(r_{ij})\bigl(\hat{\mathbf v}_{ij}-\mathbf v_i\bigr),
\label{eq:alignment}
\end{equation}
where the alignment gain is $k_a=1.2$, $\chi_i^H=1$, and $\chi_i^D=1-M_{ki}$. The original controller uses $w(r)=1$. The same term can be written as
\begin{equation}
\begin{aligned}
\mathbf u_i^{\mathrm{align}}={}&k_a\chi_i^p\sum_{j\in\mathcal K_i}w(r_{ij})\hat{\mathbf v}_{ij}\\
&-k_a\chi_i^p\left(\sum_{j\in\mathcal K_i}w(r_{ij})\right)\mathbf v_i.
\end{aligned}
\label{eq:feedback-decomposition}
\end{equation}
Suspending alignment removes both the neighbor-velocity input and the current-self-velocity feedback in this term. The H/D comparison thus estimates the effect of the complete cache-use rule, rather than an intervention on information age alone.

The four conditions cross ordered (O) or within-phase shuffled (S) histories with HOLD (H) or DROP (D):

\begin{center}
\small
\renewcommand{\arraystretch}{1.15}
\begin{tabularx}{\linewidth}{@{}>{\raggedright\arraybackslash}p{0.10\linewidth}>{\raggedright\arraybackslash}p{0.27\linewidth}>{\raggedright\arraybackslash}X@{}}
\toprule
\textbf{Code} & \textbf{Receiver history} & \textbf{Alignment during a receiver outage}\\
\midrule
OH & Ordered & HOLD: continue using cached neighbor velocities.\\
SH & Within-phase shuffled & HOLD: continue using cached neighbor velocities.\\
OD & Ordered & DROP: suspend the cached alignment contribution.\\
SD & Within-phase shuffled & DROP: suspend the cached alignment contribution.\\
\bottomrule
\end{tabularx}
\end{center}

Within each block, timing contrasts pair OH with SH, or OD with SD, holding the cache rule fixed. Cache contrasts pair OH with OD, or SH with SD, using exactly the same receiver history.

\noindent\textbf{Diagnostic alignment components.}
For the exploratory alignment-component diagnostic cohort (S4; Table~\ref{tab:cohorts}), which uses unweighted alignment, let $\mathbf r_i$ be robot $i$'s snapshot velocity at the available-to-unavailable transition, after any disturbance applied at that step. It remains fixed throughout the outage. With $d_i=|\mathcal K_i|$, define
\begin{equation}
\begin{aligned}
\mathbf A_i^{\mathrm{old}}&=k_a\left(\sum_{j\in\mathcal K_i}\hat{\mathbf v}_{ij}-d_i\mathbf r_i\right),\\
\mathbf B_i&=k_ad_i(\mathbf r_i-\mathbf v_i),\\
\mathbf A_i^{\mathrm{fresh}}&=k_a\left(\sum_{j\in\mathcal K_i}\mathbf v_j-d_i\mathbf r_i\right).
\end{aligned}
\label{eq:diagnostic}
\end{equation}
During outages, H uses $\mathbf A_i^{\mathrm{old}}+\mathbf B_i$ and D uses zero. Condition I retains only the cached-alignment component $\mathbf A_i^{\mathrm{old}}$ with a fixed self-velocity reference; F retains only the self-velocity correction $\mathbf B_i$. Q is a privileged diagnostic oracle that uses $\mathbf A_i^{\mathrm{fresh}}+\mathbf B_i$, replacing cached values with synchronous true velocities for the same ever-known neighbor set. All share the available-receiver branch and the same neighbor-eligibility rule. Cancellation of $\mathbf r_i$ recovers the full HOLD alignment, or fresh relative-velocity alignment for Q. This algebraic decomposition does not imply additive task-failure effects.

\subsection{Staged evaluation design}
\label{sec:study-design}

Table~\ref{tab:cohorts} summarizes the cohort settings and evidence roles, with NF denoting the no-outage reference. A random stream is a reproducible sequence of random numbers; fresh streams use seeds not used in the preceding cohorts. The temporal screen (S1) is followed by independent confirmation (S2), which uses fresh streams and excludes screening observations from inference. The reference extension (S3) adds conditions with no interruptions and with less frequent interruptions; validation under less frequent interruptions (S5) uses new streams independent of both S3 and S4.

\begin{table*}[!t]
\centering
\caption{Scientific cohorts and their roles. O/S denote ordered/shuffled histories and H/D denote HOLD/DROP. NF retains the disturbed task without receiver outages. Counts describe the analyzed scientific cohorts; controller qualification is reported separately. S6 is one matched cohort.}
\label{tab:cohorts}
\small
\setlength{\tabcolsep}{4pt}
\begin{tabularx}{\linewidth}{@{}>{\raggedright\arraybackslash}p{0.19\linewidth}>{\raggedright\arraybackslash}p{0.13\linewidth}>{\raggedright\arraybackslash}Xrr>{\raggedright\arraybackslash}p{0.17\linewidth}@{}}
\hline
Cohort & Setting & Conditions per block & Blocks & Rollouts & Evidence role\\
\hline
S1: temporal screen & $\eta=5,8$; frequent interruptions & OH, SH & 64 & 128 & Discovery\\
S2: fresh-stream confirmation & $\eta=5,8$; frequent interruptions & OH, SH, OD, SD & 64 & 256 & Independent confirmation\\
S3: reference extension & $\eta=5,8$; less frequent interruptions & NF, OH, SH, OD, SD & 16 & 80 & Baseline and frequency check\\
S4: mechanism screen & $\eta=8$; less frequent interruptions & O/S crossed with H, D, I, F, Q; NF & 8 & 88 & Exploratory diagnosis\\
S5: fresh-stream validation & $\eta=8$; less frequent interruptions & NF, OH, SH, OD, SD & 32 & 160 & Validation at this frequency\\
S6: within-family comparison & $\eta=8$; frequent interruptions & Two controllers, each with NF, OH, SH, OD, SD & 32 & 320 & Matched structural follow-up\\
\hline
\end{tabularx}
\end{table*}

The within-family controller comparison (S6) changes only the alignment weight from $w(r)=1$ to $w(r)=[1+(r/R)^2]^{-1/2}$, retaining all other model and task settings. Its matched comparison was completed after the weighted-controller and NF outcomes had been inspected, with the remaining fault-condition inputs and analysis fixed before their labels were observed. It is therefore an adaptive follow-up. All 32 blocks are retained; NF task-performance checks qualify interpretation and do not select the sample. Initial weighted-controller qualification required at least 12 successes and at most one collision in 16 NF trials. The subsequent no-outage task-performance check required at least 24 successes and at most two collisions among the 32 NF trials.

\subsection{Task-risk estimation and statistical analysis}
\label{sec:risk-analysis}

Our analysis treats the complete random-stream block as the independent unit. For condition $z$, task risk is $p_z=\Pr_{\omega}\{Y(z;\omega)=1\}$ over the random-stream distribution of the specified cohort. Its estimate is $\hat p_z=B^{-1}\sum_{b=1}^{B}Y_b(z)$. Each block retains all paired outcomes required by its comparison. The temporal and policy risk differences are
\begin{equation}
\begin{aligned}
\Delta_H&=p_{OH}-p_{SH},\\
\Delta_D&=p_{OD}-p_{SD},\\
\Gamma_O&=p_{OD}-p_{OH},\\
\Gamma_S&=p_{SD}-p_{SH}.
\end{aligned}
\label{eq:contrasts}
\end{equation}
Positive $\Delta$ means greater risk under ordered outages, and positive $\Gamma$ means greater risk under DROP. The timing-by-policy interaction is $\mathcal{I}=\Delta_H-\Delta_D$. For two-density cohorts, each density receives weight $1/2$, with its stratum-specific estimate also retained. Between-controller comparisons use direct paired differences of these effects, including $J_H=\Delta_H^{\mathrm{weighted}}-\Delta_H^{\mathrm{sum}}$.

\noindent\textbf{Uncertainty and decision rules.}
S1--S3 use 95\% stratified whole-block percentile bootstrap intervals~\cite{efron1979}, with 50,000 resamples and equal density weights. S4 diagnostic contrasts and S5--S6 binary comparisons use conservative paired intervals based on Clopper--Pearson bounds~\cite{clopper1934}. For $Y_A-Y_B$, discordant pairs are blocks in which the two conditions have different outcomes: $n_{10}$ counts those where A fails and B succeeds, and $n_{01}$ counts the reverse, among $B$ blocks. Given two-sided 97.5\% bounds $[L_{10},U_{10}]$ and $[L_{01},U_{01}]$ for their category probabilities, the risk-difference interval is
\begin{equation}
[L_{10}-U_{01},\;U_{10}-L_{01}]\cap[-1,1].
\label{eq:paired-interval}
\end{equation}
The union bound gives at least 95\% coverage under independent identically distributed blocks; independence between the two category counts is not required. All reported intervals are pointwise: their confidence levels apply to individual comparisons, not simultaneously to all comparisons.

For S6 interactions, a block contrast has values in $\{-2,-1,0,1,2\}$. Let $q_c$ denote the probability of a nonzero value $c$. Each $q_c$ receives a Clopper--Pearson interval at confidence $1-0.05/4$. The mean's lower bound is $\sum_{c>0}cL_c+\sum_{c<0}cU_c$; the upper bound interchanges $L_c$ and $U_c$. The interval is intersected with $[-2,2]$. Secondary bootstrap summaries do not replace the primary intervals or establish equivalence.

S2 temporal confirmation requires the equally weighted $\Delta_H\ge0.10$, its interval strictly above zero, and positive point estimates at both densities. The additional cache-benefit criteria require $\mathcal{I}\ge0.10$ with its interval strictly above zero, $\Gamma_O$ with its interval strictly below zero, and $(\Gamma_O+\Gamma_S)/2\le0$. The last condition concerns the point estimate and is not a non-inferiority test. 

\noindent\textbf{Task failures and collision timing.}
We count the three failure categories separately using the priority rules in Table~\ref{tab:task-outcomes}. S3--S6 use descriptive 95\% Wilson score intervals for cell risks~\cite{wilson1927}. The cumulative collision incidence is the fraction of all assigned trials that have collided by step $k$:
\begin{equation}
\widehat F_{C,z}(k)=\frac1B\sum_{b=1}^{B}
\mathbf1\!\left\{\substack{\text{rollout }b\text{ in }z\\
\text{collides by step }k}\right\}.
\label{eq:collision-incidence}
\end{equation}
The denominator includes every assigned trial, including collisions before the disturbance. A trial that has already collided remains counted at all later steps. The resulting curve shows whether collisions happened earlier under one condition, even when both conditions eventually have the same number of task failures.

\section{Results}
\label{sec:results}
\label{sec:results-exposure}

We compared task failure under ordered and shuffled receiver outages, first under HOLD and DROP and then across interruption frequencies and controllers. Cohorts are analyzed separately. All intervals below are 95\% intervals from Section~\ref{sec:risk-analysis}; risk differences are in percentage points (pp).

The exposure checks found no discrepancies across the scientific cohorts. In all 256 S2 rollouts, executed receiver histories matched their planned prefixes, paired inputs retained the required outage counts and joint-state frequencies, and motion-noise inputs agreed within each block.

Table~\ref{tab:exposure-results} shows how early collisions shortened the exposure actually consumed. At $\eta=8$, each condition had 760,505 planned unavailable-receiver steps across 32 blocks. Ordered DROP consumed 113,180, compared with 760,505 under shuffled HOLD.

\begin{table*}[!t]
\centering
\caption{Planned and consumed unavailable-receiver steps in S2. Each entry aggregates 32 trajectories in one condition; the planned total is identical across OH, SH, OD, and SD at each density. Matching was also verified separately for each receiver and phase. Consumed totals can differ because a collision ends the trial.}
\label{tab:exposure-results}
\small
\begin{tabular}{@{}crrrrr@{}}
\toprule
 & Planned, each condition & \multicolumn{4}{c}{Consumed}\\
\cmidrule(l){3-6}
$\eta$ & & OH & SH & OD & SD\\
\midrule
5 & 761,620 & 748,548 & 761,620 & 207,631 & 545,515\\
8 & 760,505 & 702,140 & 760,505 & 113,180 & 294,719\\
\bottomrule
\end{tabular}
\end{table*}

\renewcommand{\floatpagefraction}{0.85}
\renewcommand{\dblfloatpagefraction}{0.85}

\subsection{Do ordered outages increase failures under HOLD?}
\label{sec:results-confirmation}

\begin{figure}[!t]
\centering
\includegraphics[width=\linewidth]{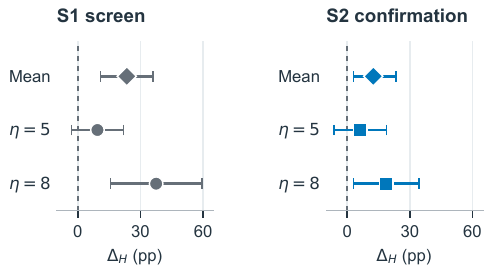}
\caption{Failure-risk differences under HOLD in initial screening and independent confirmation. Positive values mean more failures under ordered than shuffled interruptions. Error bars show 95\% stratified paired-bootstrap intervals (50,000 resamples). Diamonds show the average across the two densities, weighted equally; other markers show each density separately, with 32 blocks per density.}
\label{fig:timing-results}
\end{figure}

On the independent S2 streams, ordered outages increased the equally weighted HOLD failure risk by $12.50$~pp, $[3.13,23.44]$~pp (Fig.~\ref{fig:timing-results}). The earlier S1 screen gave $23.44$~pp, $[10.94,35.94]$~pp. The S2 difference exceeded 10~pp, its interval stayed above zero, and both density-specific estimates were positive, meeting the confirmation criteria.

At $\eta=8$, ordered HOLD failed in 11/32 trajectories, compared with 5/32 under shuffled HOLD: $\Delta_H=18.75$~pp, $[3.13,34.38]$~pp. At $\eta=5$, the counts were 29/32 and 27/32, giving $6.25$~pp, $[-6.25,18.75]$~pp. The lower-density interval included zero, so the confirmation applies to the equally weighted two-density comparison.

\subsection{Does suspending cached alignment reduce failures?}
\label{sec:results-saturation}

Suspending cached alignment increased failures from 72/128 under HOLD to 127/128 under DROP across the two S2 densities and both timing conditions. The equal-density, equal-timing mean increase was $42.97$~pp, $[35.16,50.78]$~pp. This corresponds to a 76.39\% increase relative to the HOLD risk. The increases were $\Gamma_O=37.50$~pp, $[28.13,46.88]$~pp, under ordered outages and $\Gamma_S=48.44$~pp, $[39.06,57.81]$~pp.

\begin{figure*}[!t]
\centering
\includegraphics[width=\textwidth]{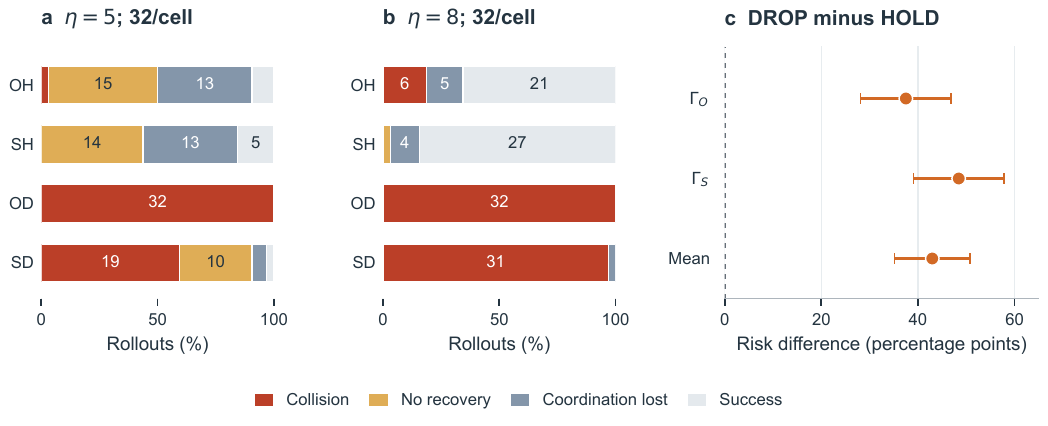}
\caption{Task outcomes and cache-policy comparisons in S2 with frequent interruptions. (a,b) Each bar shows all 32 trials for one condition, grouped by outcome. Counts are labeled for groups of at least four trials. O/S denotes ordered/shuffled interruptions, and H/D denotes HOLD/DROP. (c) DROP-minus-HOLD increases in failure risk for each interruption order and their mean, averaging the two densities equally. Error bars show 95\% paired-bootstrap intervals.}
\label{fig:cache-results}
\end{figure*}

Collisions accounted for seven of the 128 HOLD trajectories and 114 DROP trajectories (Fig.~\ref{fig:cache-results}a,b). At $\eta=8$, ordered DROP produced 32 collisions; shuffled DROP produced 31 collisions and one terminal coordination loss. Both conditions therefore failed in all 32 trajectories, while HOLD retained 21/32 and 27/32 successes under ordered and shuffled outages. At $\eta=5$, DROP failed in 32/32 ordered and 31/32 shuffled trajectories.

With nearly every DROP trajectory failing, its equally weighted timing difference was only $1.56$~pp, $[0,4.69]$~pp, compared with $12.50$~pp under HOLD. The interaction was $\mathcal{I}=10.94$~pp, $[0,21.88]$~pp. The interaction interval reached zero, so the data did not establish a difference between the HOLD and DROP timing effects. DROP also failed the criteria requiring lower failure under ordered outages and no increase in mean failure across histories.

These outcomes show failure saturation under DROP: almost all trials failed under either interruption schedule. The small observed timing difference therefore accompanied poor task completion, not improved reliability.

\subsection{Does failure saturation persist when interruptions are less frequent?}
\label{sec:results-mild}

The comparison with frequent interruptions placed DROP near the failure ceiling. We next examined whether the small observed difference between outage histories persisted when interruptions occurred less often.

Without receiver outages, S3 still failed in 5/8 trajectories at $\eta=5$ and 2/8 at $\eta=8$. With less frequent interruptions, its equally weighted HOLD timing difference was $31.25$~pp, $[0,56.25]$~pp.

\begin{figure}[!t]
\centering
\includegraphics[width=\linewidth]{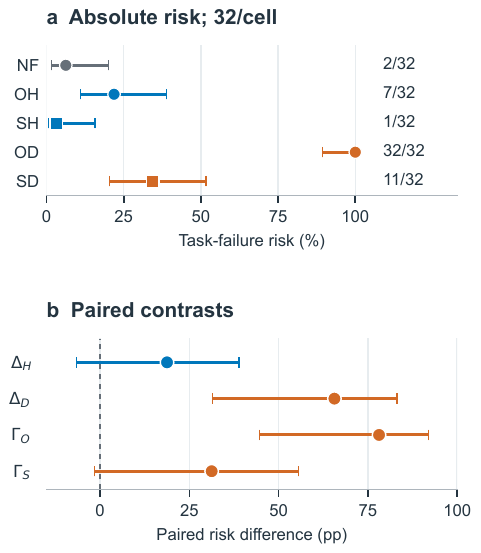}
\caption{Validation using new random streams (S5), with less frequent interruptions at $\eta=8$. (a) Failure rates and counts, with descriptive 95\% Wilson intervals. Circles and squares distinguish ordered and shuffled conditions; gray marks the no-outage reference (NF). (b) Paired differences in failure risk between interruption orders and cache policies, with conservative 95\% intervals constructed from Clopper--Pearson bounds (Section~\ref{sec:risk-analysis}).}
\label{fig:mild-results}
\end{figure}

In the separate 32-stream S5 validation at $\eta=8$, NF succeeded in 30/32 trajectories. Ordered HOLD failed in 7/32 trajectories, compared with 1/32 under shuffled HOLD (Fig.~\ref{fig:mild-results}a). The resulting difference was $18.75$~pp, with the designated conservative interval $[-6.62,38.94]$~pp. The point estimate was positive, but the interval did not exclude zero.

DROP no longer failed in nearly every shuffled trajectory. Ordered DROP failed in 32/32 trajectories, compared with 11/32 under shuffled DROP, giving $\Delta_D=65.63$~pp, $[31.55,83.16]$~pp (Fig.~\ref{fig:mild-results}b). DROP-minus-HOLD increases were $78.13$~pp, $[44.72,91.92]$~pp, under ordered outages and $31.25$~pp, $[-1.50,55.61]$~pp, under shuffled outages. The shuffled policy interval included zero.

The validation therefore shows that near-universal failure under both DROP histories did not persist when interruptions occurred less often. Both HOLD intervals for less frequent interruptions included zero, so independent confirmation of a HOLD timing effect remains limited to frequent interruptions.

\subsection{How does task completion vary across alignment components?}
\label{sec:results-diagnostic}

S4 examines task completion when alignment during outages uses current neighbor information or retains only feedback based on each robot's own velocity. Under ordered outages, Q completed all eight trials using privileged synchronous neighbor velocities, while the feedback-only F completed only one (Table~\ref{tab:diagnostic-results}). Most HOLD trials also completed the task.

NF failed in 2/8 trajectories. Under HOLD, ordered H failed in 1/8 and shuffled H in 2/8, giving a secondary bootstrap difference of $-12.50$~pp, $[-50.00,25.00]$~pp. These estimates use 88 scientific trajectories in eight complete blocks.

In this screen, retaining own-motion feedback alone therefore did not match the task completion observed with the full HOLD alignment. The paired intervals do not establish whether outdated neighbor inputs or the removal of own-motion feedback caused the HOLD--DROP difference.

\begin{table}[!t]
\centering
\caption{Primary component diagnostics in S4 under ordered outages. Counts are failures out of eight matched trajectories. Differences and conservative 95\% paired intervals are in pp; Q is a privileged diagnostic oracle.}
\label{tab:diagnostic-results}
\small
\setlength{\tabcolsep}{3.5pt}
\begin{tabular}{@{}lccc@{}}
\toprule
Contrast & Failures, A/B & Difference & 95\% interval\\
\midrule
H $-$ Q & 1/8 vs.\ 0/8 & 12.50 & $[-42.02,57.55]$\\
D $-$ F & 8/8 vs.\ 7/8 & 12.50 & $[-42.02,57.55]$\\
\bottomrule
\end{tabular}
\end{table}

\subsection{What do the within-family comparisons reveal about task risk and collision timing?}
\label{sec:results-family}

The final follow-up applies the timing and cache comparisons to a distance-weighted variant of the original controller.

\begin{figure}[!t]
\centering
\includegraphics[width=\linewidth]{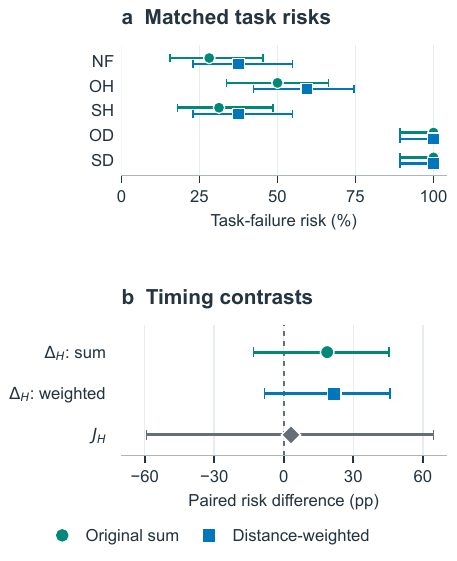}
\caption{S6 controller comparison with frequent interruptions at $\eta=8$ and 32 matched trials per condition. (a) Failure risks for the original unweighted-sum and distance-weighted controllers, with descriptive 95\% Wilson intervals. (b) HOLD timing risk differences for each controller and the difference between these effects, $J_H$ (weighted minus original). The conservative intervals use Clopper--Pearson bounds as described in Section~\ref{sec:risk-analysis}.}
\label{fig:family-results}
\end{figure}

In S6, the original controller completed the no-outage task in 23/32 trajectories, compared with 20/32 for the weighted variant (Fig.~\ref{fig:family-results}a). The variant had passed its initial 16-run qualification with 13 successes and one collision, but its 20/32 successes in the subsequent no-outage task-performance check fell below the requirement of at least 24. The adaptive follow-up comprised 32 matched ten-condition blocks: 160 weighted-controller trajectories, 32 original-controller NF trajectories, and 128 original-controller fault trajectories.

Under HOLD, original-controller failures were 16/32 under ordered outages and 10/32 under shuffled outages. The weighted-controller counts were 19/32 and 12/32. Their timing differences were $18.75$~pp, $[-12.95,45.39]$~pp, and $21.88$~pp, $[-8.23,45.88]$~pp, respectively. The direct weighted-minus-original difference was $J_H=3.13$~pp, $[-59.29,64.56]$~pp (Fig.~\ref{fig:family-results}b).

Under DROP, all trajectories failed under both histories in both controllers. Relative to HOLD, the original-controller risk increases were $50.00$~pp, $[16.90,70.30]$~pp, under ordered outages and $68.75$~pp, $[34.71,85.49]$~pp, under shuffled outages. The weighted-controller increases were $40.63$~pp, $[8.96,61.73]$~pp, and $62.50$~pp, $[28.47,80.74]$~pp, respectively. Both observed DROP timing differences were zero, with conservative intervals of $[-12.80,12.80]$~pp.

\begin{figure}[!t]
\centering
\includegraphics[width=\linewidth]{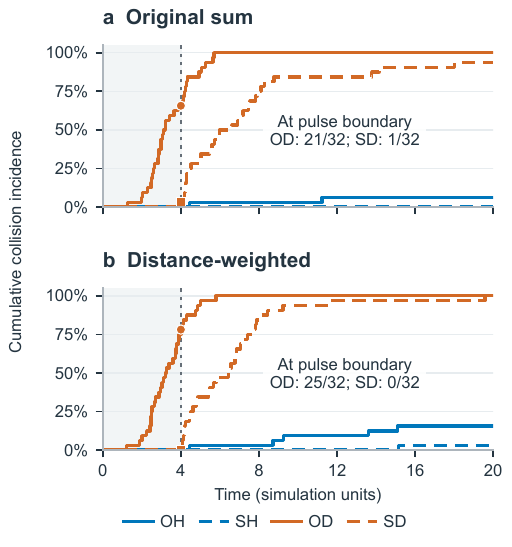}
\caption{Collisions over time in S6. At each step, the curves show the fraction of all 32 trials per condition that have collided by that step. Solid and dashed lines denote ordered and shuffled interruptions; blue and orange denote HOLD and DROP. The vertical line marks committed state 160 (4 simulation time units). Counts there include collisions through that state, before the disturbance at the start of control step 160.}
\label{fig:collision-results}
\end{figure}

Figure~\ref{fig:collision-results} compares ordered and shuffled collision-time profiles within each controller. By the pulse boundary at committed step 160, ordered DROP had produced 21/32 collisions in the original controller and 25/32 in the weighted controller, compared with 1/32 and 0/32 under shuffled DROP. At the horizon, original ordered DROP had 32 collisions, while original shuffled DROP had 30 collisions and two coordination losses. Both weighted DROP groups had 32 collisions.

In both controllers, all DROP trials failed under either schedule, but more collisions occurred before the disturbance with ordered interruptions. Under HOLD, the intervals did not establish a timing effect in either controller or a difference between controllers.

\section{Discussion}
\label{sec:discussion}
\label{sec:discussion-timing}

Our comparisons show that interruption order and the use of stored information affect whether a swarm completes its task within the allotted time. Their effects vary with how frequently interruptions occur, so a small difference between schedules must be read alongside the swarm's ability to finish the task.

Withholding information can help or hinder a swarm depending on the task. Partially failed robots can impede collective taxis through their continued influence on other robots~\cite{bjerknes2013}, whereas probabilistically ignoring messages can improve adaptation in proximity-network foraging~\cite{rausch2020}. When stored neighbor velocities guide movement, however, withholding them also removes feedback that may help robots stay coordinated.

\label{sec:discussion-saturation}
During frequent interruptions, stopping the use of stored neighbor velocities for alignment increased failures while reducing the difference between schedules. When almost every trial fails under both schedules, final failure rates have little room to differ. Yet collisions occurred at different times (Fig.~\ref{fig:collision-results}), showing that similar failure rates need not mean similar behavior throughout a trial. With less frequent interruptions, shuffled schedules could succeed under DROP, and the difference between schedules was larger. Absolute failure rates show whether the swarm can still complete its task, while failure times reveal differences hidden by the final counts.

\label{sec:discussion-mechanisms}
One possible explanation concerns how alignment uses both neighbors' velocities and the robot's own current velocity. Suspending alignment removes both terms; keeping the own-velocity term may help constrain motion during outages, but the component comparisons did not establish this explanation (Section~\ref{sec:results-diagnostic}). Related work on actuator-side compensation also shows that no single rule performs best in every setting~\cite{schenato2009}, supporting assessment of information-handling rules within the complete control system. Assessing whether the swarm finishes its task complements the stability conditions of Hespe et al.~\cite{hespe2024}.

\label{sec:discussion-boundaries}
These findings concern imposed receiver outages and fixed task criteria in one simulated controller family. Shuffling changes several timing features at once, and the small component comparisons leave the failure mechanism unresolved. Larger preregistered comparisons could clarify which feedback terms matter. Given the adaptive follow-up and the weighted controller's missed no-outage performance threshold, tests with other controllers remain important; measured outage traces and physical robots would further test how widely the findings apply.

\section{Conclusion}
\label{sec:conclusion}
We used paired simulations of a 60-robot swarm to study how the order of communication outages affects recovery. We changed the order of outages while preserving each robot’s planned downtime and how often the same groups lost reception together. During frequent outages, the swarm failed more often under the original schedules than under the shuffled schedules when robots continued to align using stored neighbor velocities. When we suspended that alignment, nearly every trial failed under either schedule.

We also found that identical final failure rates could conceal large differences in when collisions occurred. In one follow-up comparison, all 32 trials failed under each schedule, yet 21 trials had already ended in collision before the disturbance under the original schedules, compared with just one under the shuffled schedules. Our results show why comparisons of outage schedules should consider both how often the swarm fails and when collisions occur. Testing additional controllers and replaying measured outages on physical robots would help establish how broadly these findings apply which we plan to do as future work.

\section*{Acknowledgment}
\textbf{Use of AI tools.} ChatGPT (OpenAI) and other AI tools were used for language assistance,
including grammar correction, wording refinement, and improvements in readability and clarity. We accessed these tools through AI-VERDE~\cite{mithun2025ai}. Figures~1--3 were generated using AI. All scientific content, methodology, algorithms, experiments, analyses, interpretations, and conclusions were developed and verified by the authors.

\end{document}